\ifdefined\XeTeXversion
  \RequirePackage[OT1]{fontenc}
\fi
\documentclass[letterpaper,10pt,conference]{ieeeconf}
\IEEEoverridecommandlockouts
\usepackage{amsmath,amsfonts}
\usepackage{array}
\usepackage{booktabs}
\usepackage{algorithm}
\usepackage{algpseudocode}
\usepackage[table]{xcolor}
\definecolor{oursgray}{gray}{0.93}
\usepackage{stfloats}
\usepackage{graphicx}
\usepackage{cite}

\newcommand{\best}[1]{{\boldmath\textbf{#1}}}
\newcommand{\sci}[2]{$#1\!\times\!10^{#2}$}
\newcommand{\secondbest}[1]{\underline{#1}}

\title{Kernel-Guided Optimal Transport for Visual Token Compression\\
in Vision--Language--Action Policies}
\author{%
\authorblockN{Haoyuan Guan$^{1,3,*}$, Yue Cao$^{2,3,*}$, Haojia Gao$^{1,3}$,
Guanqiu Guo$^{1,3}$,\\
Bokui Chen$^{1}$, Zhuo Zou$^{2,\dagger}$, and Xueqian Wang$^{1,\dagger}$}
\authorblockA{$^{1}$Tsinghua Shenzhen International Graduate School, Tsinghua University, Shenzhen, China\\
$^{2}$Fudan University, Shanghai, China \qquad $^{3}$Everwise-Tech Co., Ltd.\\[2pt]
$^{*}$Equal contribution. \qquad $^{\dagger}$Corresponding authors.}%
}

\begin{document}
\bstctlcite{IEEEral:BSTcontrol}

\maketitle
\thispagestyle{empty}
\pagestyle{empty}

\begin{abstract}
Vision--language--action policies process long visual sequences each time they predict a new action chunk. Many tokens describe the same surface and add to prediction cost, while a few patches carry distinct cues about the end effector or target. We propose KGOT-VLA, a training-free method that compresses visual tokens at the input to a frozen policy's language backbone. It probes current visual features with time-aligned action queries from the last prediction adopted by the controller. A joint affinity kernel combines visual similarity and query responses to select complementary anchors and guide optimal transport of source features to them. The compressed visual tokens retain anchor positions and use mass-dependent attention biases. We measure prediction latency on an RTX~4090. At 87.5\% pruning on LIBERO, KGOT-VLA speeds up prediction by $1.62\times$ for OpenVLA-OFT and $1.20\times$ for $\pi_{0.5}$. Their success rates are 96.55\% and 95.75\%, compared with 97.00\% and 96.90\% unpruned. At 75\% pruning on RoboTwin 2.0, FlashVLA $\pi_{0.5}$ and DM0.5 achieve $1.47\times$ and $1.41\times$ speedups, with success rates of 88.86\% and 92.28\%, respectively.
On a physical robot, $\pi_{0.5}$ at 75\% pruning succeeds in 28 of 30 bottle pick-and-place trials and 25 of 30 BinFill trials, matching its unpruned success rates on both tasks.
\end{abstract}

\begin{keywords}
Deep Learning Methods, Deep Learning in Grasping and Manipulation, Perception-Action Coupling, Vision--Language--Action Models, Visual Token Compression.
\end{keywords}

\section{Introduction}
\label{sec:introduction}
Vision--language--action (VLA) policies turn images and language instructions into robot actions~\cite{bai2026foundation}. Pretrained backbones and large manipulation datasets help these policies generalize across objects and tasks~\cite{brohan2023rt2,kim2024openvla,black2025pi05,oneill2024openx}. Processing a long visual sequence at each replanning step adds to prediction latency~\cite{yang2025efficientvla}.

\begin{figure}[!t]
\centering
\includegraphics[width=\columnwidth]{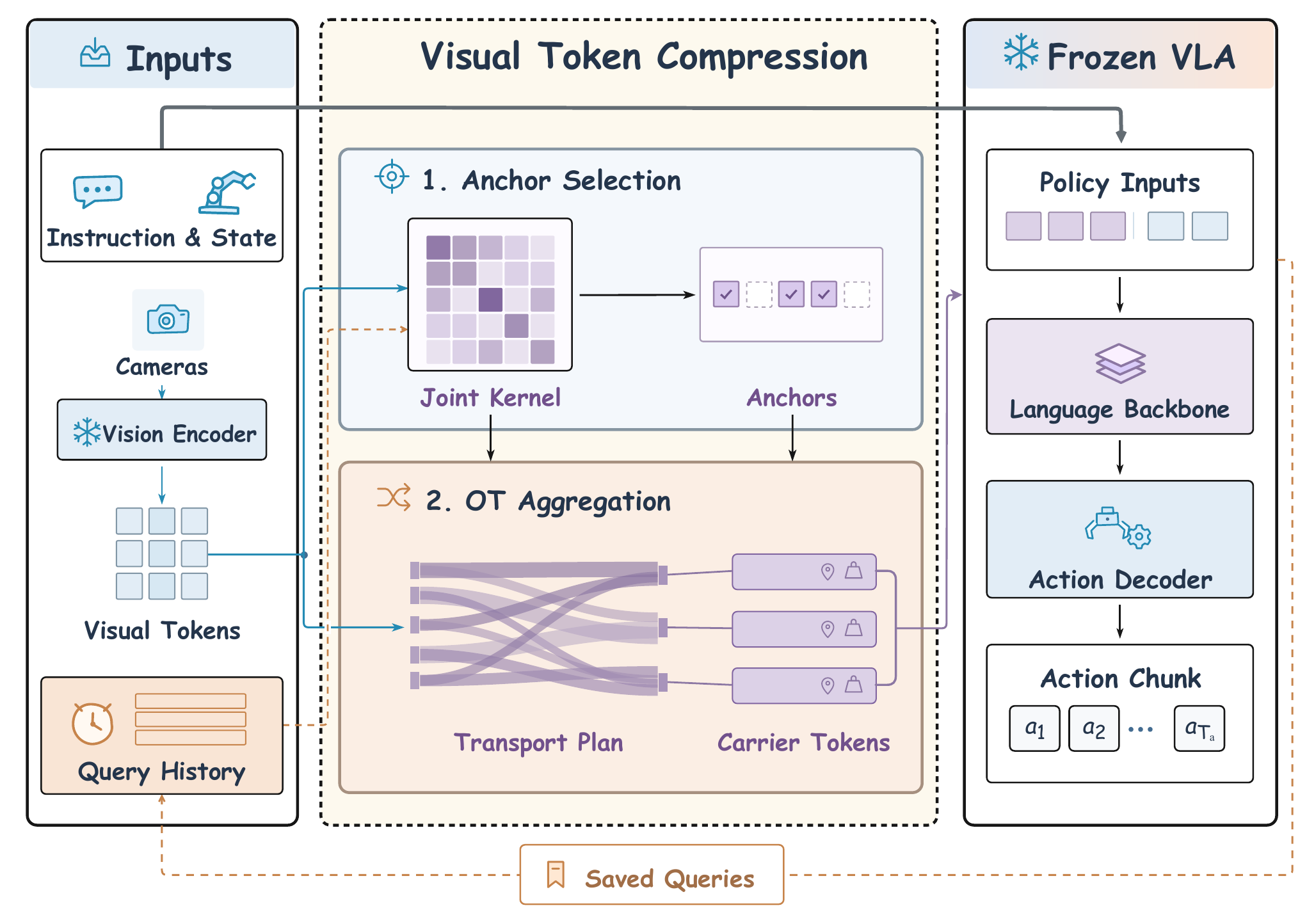}
\caption{KGOT-VLA at replanning. The controller supplies action queries from its last adopted prediction. When suitable queries are available, compression reduces the current visual sequence before the first language layer.}
\label{fig:overview}
\end{figure}

\begin{figure*}[!t]
\centering
\includegraphics[width=\textwidth]{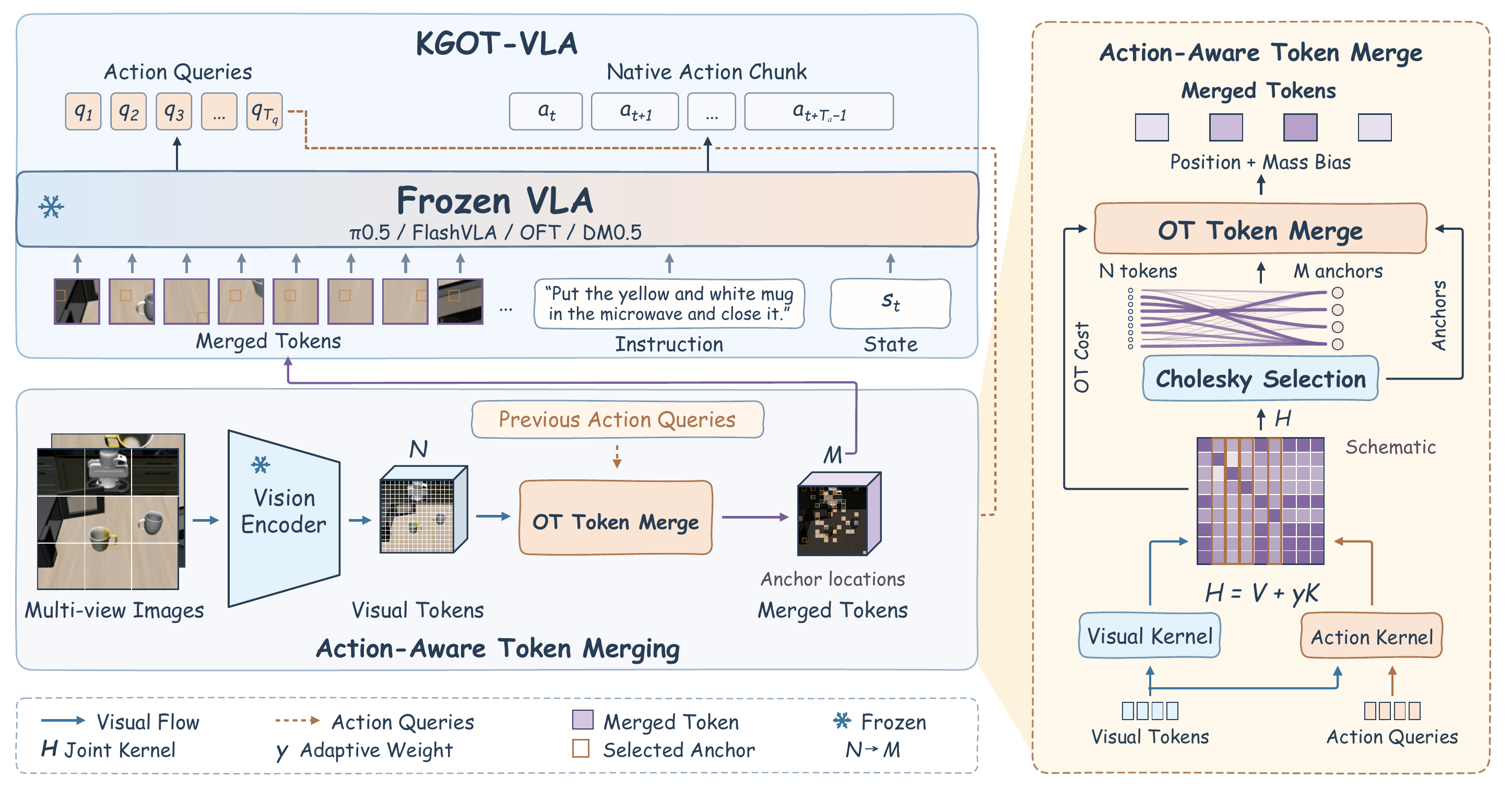}
\caption{Per-camera carrier token construction. The joint kernel combines visual affinities with affinities between token responses to historical action queries. It guides the selection of $M$ anchors and transport of source features. Each carrier token blends an anchor feature with a transport barycenter, keeps the anchor position, and uses the received mass to set its attention bias.}
\label{fig:architecture}
\end{figure*}

To approach a grasp, a policy must infer where its fingertips are relative to the intended contact surface. The image may encode this relationship in just a few patches around the fingertips and the target, while many other patches describe the same work surface. Under a fixed visual budget, the compressor must decide which patches should remain distinct and how to distribute information from the full sequence among them.

KGOT-VLA selects anchors and aggregates source features before the first language layer, so the reduced sequence passes through the entire language backbone (Fig.~\ref{fig:overview}). We probe the current visual features with action queries from the last prediction adopted by the controller. We combine these responses with visual similarity in a joint kernel that guides both selection and transport. Our contributions are as follows:

\begin{itemize}
\item We construct a joint affinity kernel from current visual features and their responses to historical action queries. Pivoted Cholesky uses this kernel to select complementary anchors. The same kernel defines the source-to-anchor transport costs.
\item We formulate feature aggregation as source-constrained entropic optimal transport with free receiver masses. The closed-form plan distributes source mass over the selected anchors. We call the compressed visual outputs carrier tokens. They retain anchor positions and use mass-dependent attention biases.
\item On LIBERO at 87.5\% pruning, KGOT-VLA achieves 96.55\% success on OpenVLA-OFT ($1.62\times$ speedup) and 95.75\% on $\pi_{0.5}$ ($1.20\times$). On RoboTwin 2.0 at 75\% pruning, it achieves 88.86\% on FlashVLA $\pi_{0.5}$ ($1.47\times$) and 92.28\% on DM0.5 ($1.41\times$).
On the robot, $\pi_{0.5}$ succeeds in 28/30, 29/30, and 28/30 bottle placements at 0\%, 50\%, and 75\% pruning, respectively, and in 25/30 BinFill trials at each rate.
\end{itemize}

\section{Related Work}
\label{sec:related}

\subsection{Vision--Language--Action Models}
RT-2 and OpenVLA adapt pretrained vision--language models for robot control~\cite{brohan2023rt2,kim2024openvla}. The $\pi_0$ family predicts continuous action chunks through flow matching~\cite{black2024pi0,black2025pi05}. TinyVLA and Refined Policy Distillation use compact policies~\cite{wen2025tinyvla,julg2025rpd}. FAST uses frequency-domain action tokenization, and OpenVLA-OFT predicts action chunks in parallel~\cite{pertsch2025fast,kim2025oft}.

\subsection{Token Pruning and Inference Acceleration}
Vision backbones reduce computation through token pruning, spatial sparsification, and early exits~\cite{rao2021dynamicvit,rao2023spatial,yin2022avit}. EViT fuses low-attention tokens, and ToMe merges similar tokens~\cite{liang2022evit,bolya2023tome}. For vision--language models, FastV uses early-layer attention~\cite{chen2024fastv}, SparseVLM and PuMer use text signals~\cite{zhang2025sparsevlm,cao2023pumer}, and CDPruner selects diverse instruction-conditioned tokens~\cite{zhang2025cdpruner}.

VLA compressors use historical cues to select tokens~\cite{wang2026specprune,liu2026vlapruner} or attention across layers to guide pruning~\cite{ma2026safe,shi2026saprune}. EfficientVLA combines token pruning, layer pruning, and action-decoder caching~\cite{yang2025efficientvla}. TEAM-VLA merges tokens within the backbone using action-guided matching~\cite{ye2026teamvla}. AVIOT and OTT-Vid use optimal transport for video aggregation and budget allocation, respectively~\cite{yin2026aviot,kang2026ottvid}. KGOT-VLA uses a shared visual and action-response kernel to select anchors and aggregate current tokens by transport with free receiver masses.

\section{Method}
\label{sec:method}

\subsection{Problem Setting}
At replanning step $t$, the frozen policy $\pi_\theta$ with parameters $\theta$ takes multi-view images $I_t$, an instruction $\ell$, and proprioceptive state $\mathbf s_t$ as input. It predicts an action chunk $\mathbf A_t=\pi_\theta(I_t,\ell,\mathbf s_t)$ of $T_a$ actions, each of dimension $d_a$. The controller requests a new chunk every $E$ executed actions.

The vision encoder processes all images at each request. For each camera, let $\mathbf X\in\mathbb R^{N\times d}$ contain the $N$ visual features as rows $\mathbf x_i^\top$. At pruning rate $\rho$, KGOT-VLA replaces these features with $M=(1-\rho)N$ carrier tokens ($1\le M\le N$) before the first language layer (Fig.~\ref{fig:architecture}). The policy uses all $N$ tokens when $\rho=0$ or no valid query history is available. Language and state inputs are unchanged.

\subsection{Query Guidance from Prediction History}
\label{sec:guidance}
We use action queries from the last prediction adopted by the controller to estimate how each current visual token contributes to the policy's attention output. We align the stored queries to the current control step using their action timestamps. When the previous action chunk has been fully executed, we reuse all its action queries as historical proxies for the current prediction. This gives $T_q$ query slots indexed by $u=1,\ldots,T_q$. The controller clears the history at episode reset.

For head $h$ of dimension $d_h$, we project the current features to keys $\mathbf k_i^h$ and values $\mathbf v_i^h$. The aligned query $\widehat{\mathbf q}^h(u)$ assigns attention weights $a_i^h(u)$ across the $N$ tokens of one camera. Each head's output projection $\mathbf W_O^h$ maps values to a common space of dimension $d_o$. Summing across heads gives token $i$'s response $\mathbf g_i(u)$.
\begin{equation}
\begin{aligned}
a_i^h(u)&=\operatorname{softmax}_i\!\left(
  \widehat{\mathbf q}^h(u)^\top\mathbf k_i^h/\sqrt{d_h}\right),\\
\mathbf g_i(u)&=\sum_h a_i^h(u)\,\mathbf W_O^h\mathbf v_i^h.
\end{aligned}
\label{eq:response}
\end{equation}
To compare responses across tokens while keeping query slots distinct, we project each response to $r=128$ dimensions and concatenate the equally weighted projections into a signature $\mathbf z_i$.
\begin{equation}
\mathbf z_i=\operatorname{concat}_{u=1}^{T_q}
  \left(\mathbf R\mathbf g_i(u)\right).
\label{eq:signature}
\end{equation}
The fixed Rademacher matrix $\mathbf R\in\mathbb R^{r\times d_o}$ has entries $\pm1/\sqrt r$.

\subsection{Joint Affinity Kernel}
\label{sec:selection}
Two tokens can look alike yet contribute differently to a predicted action. We therefore compare both their visual features and their query responses. Let $\mathbf Z\in\mathbb R^{N\times d_z}$ stack the signatures $\mathbf z_i^\top$ as rows, with $d_z=T_qr$. To put the two terms on comparable scales, $\mathcal N$ divides each Gram matrix by its mean diagonal entry, floored at $10^{-12}$. The resulting per-camera kernel is
\begin{equation}
\mathbf H=
\underbrace{\mathcal N(\mathbf X\mathbf X^\top)}_{\mathbf V}
+\gamma\,\underbrace{\mathcal N(\mathbf Z\mathbf Z^\top)}_{\mathbf K}.
\label{eq:kernel}
\end{equation}
For $S_v$ aligned visual streams, the visual kernel $\mathbf V$ averages their separately normalized Gram matrices.

The weight $\gamma$ of the action kernel $\mathbf K$ is a weighted average of attention over tokens, heads, and slots. Each weight $\lambda_i^h(u)$ combines attention and projected value energy.
\begin{equation}
\begin{aligned}
\lambda_i^h(u)&=a_i^h(u)\,
   \bigl\|\mathbf R\mathbf W_O^h\mathbf v_i^h\bigr\|_2^2,\\
\gamma&=\frac{\sum_{i,h,u}\lambda_i^h(u)\,a_i^h(u)}
                  {\sum_{i,h,u}\lambda_i^h(u)}.
\end{aligned}
\label{eq:gamma}
\end{equation}
In Algorithm~\ref{alg:graphot}, $\mathbf a$ and $\boldsymbol\lambda$ collect the attention and weight entries in the same order. We set $\gamma=0$ if all weights vanish. Since $\gamma\in[0,1]$, $\mathbf H$ is a nonnegative combination of Gram matrices and is positive semidefinite.

\subsection{Complementary Anchor Selection}
We select $M$ anchors by pivoted Cholesky factorization of $\mathbf H$~\cite{harbrecht2012cholesky}. Each residual $e_i$ measures the squared length of token $i$'s joint feature outside the span of the anchors selected so far. Initially the anchor set $\mathcal S$ is empty and $e_i=H_{ii}$. At step $j$, we choose the unselected token $\sigma_j$ with the largest residual and add it to $\mathcal S$.

If $e_{\sigma_j}>0$, we compute column $j$ of the Cholesky factor~$\mathbf L$ and update each residual $e_i$.
\begin{equation}
\begin{aligned}
L_{ij}&=\frac{H_{i,\sigma_j}-\sum_{q=1}^{j-1}L_{iq}L_{\sigma_j,q}}
              {\sqrt{e_{\sigma_j}}},\\
e_i&\gets\max\{e_i-L_{ij}^2,0\}.
\end{aligned}
\label{eq:cholesky}
\end{equation}
Subtracting $L_{ij}^2$ discounts the direction captured by the new anchor. Thus, after selecting one patch on a uniform surface, other patches with similar appearance and query responses lose priority. If the numerical rank is exhausted, we fill the budget with distinct remaining indices.

This rule also has a geometric interpretation. For a nonsingular principal submatrix $\mathbf H_{\mathcal S}$ and a candidate $i\notin\mathcal S$, the Schur complement gives $\det\mathbf H_{\mathcal S\cup\{i\}}=e_i\det\mathbf H_{\mathcal S}$. The largest residual therefore maximizes the volume spanned by the anchors after one addition.

\begin{algorithm}[!b]
\caption{KGOT-VLA at Replanning}
\label{alg:graphot}
\begin{algorithmic}[1]
\Require $I_t,\ell,\mathbf s_t,t,\mathcal H,\rho,\epsilon,\beta$ and policy $\pi_\theta$
\Ensure Predicted chunk $\mathbf A_t$ and adopted history $\mathcal H$
\State $\mathcal V\gets\operatorname{Encode}(I_t)$
\State $\mathcal H_{\mathrm{a}}\gets\operatorname{AlignHistory}(\mathcal H,t)$
\If{$\rho>0$ and $\mathcal H_{\mathrm a}\ne\emptyset$}
    \State $M\gets(1-\rho)N$
    \For{each camera $c$}
        \State $(\mathbf a,\mathbf Z,\boldsymbol\lambda)\gets
            \operatorname{Probe}(\mathcal V_c,\mathcal H_{\mathrm a})$
            \hfill \eqref{eq:response}--\eqref{eq:signature}
        \State $\gamma\gets\operatorname{WeightedMean}(\mathbf a,\boldsymbol\lambda)$ \hfill \eqref{eq:gamma}
        \State $\mathbf H\gets\operatorname{Kernel}(\mathcal V_c,\mathbf Z,\gamma)$ \hfill \eqref{eq:kernel}
        \State $\boldsymbol\sigma\gets\operatorname{Pivot}(\mathbf H,M)$ \hfill \eqref{eq:cholesky}
        \State $\mathbf C\gets\operatorname{Cost}(\mathbf H,\boldsymbol\sigma)$ \hfill \eqref{eq:cost}
        \State $\mathbf P\gets N^{-1}\operatorname{softmax}_{\mathrm{row}}(-\mathbf C/\epsilon)$ \hfill \eqref{eq:plan}
        \State $\mathcal V_c\gets\operatorname{Aggregate}(\mathcal V_c,\boldsymbol\sigma,\mathbf P,\beta)$
            \hfill \eqref{eq:barycenter}--\eqref{eq:carrier}
    \EndFor
\EndIf
\State $(\mathbf A_t,\mathcal H_t)\gets\operatorname{Predict}(\mathcal V,\ell,\mathbf s_t,t)$
\If{the controller adopts $\mathbf A_t$}
    \State $\mathcal H\gets\mathcal H_t$
\EndIf
\State \Return $(\mathbf A_t,\mathcal H)$
\end{algorithmic}
\end{algorithm}

\subsection{From Kernel-Guided Transport to Carrier Tokens}
\label{sec:transport}
The same kernel defines the transport cost matrix $\mathbf C\in\mathbb R^{N\times M}$. For source $i$ and anchor $\sigma_j$ with nonzero norms, we use their cosine dissimilarity
\begin{equation}
C_{ij}=\max\left\{0,\,1-
\frac{H_{i,\sigma_j}}{\sqrt{H_{ii}H_{\sigma_j,\sigma_j}}}\right\}.
\label{eq:cost}
\end{equation}
If either feature has zero norm, we set $C_{ij}=1$.

Each source token contributes mass $1/N$. We leave the mass received by each anchor free so that one anchor can represent many similar patches while another represents a single distinctive patch. With entropy coefficient $\epsilon>0$, the transport plan $\mathbf P\in\mathbb R^{N\times M}$ solves the source-constrained problem~\cite{cuturi2013sinkhorn}
\begin{equation}
\begin{aligned}
\min_{\mathbf P\ge0}\quad&
  \sum_{i,j}P_{ij}\bigl[C_{ij}+\epsilon(\log P_{ij}-1)\bigr]\\
\text{subject to}\quad&
  \sum_j P_{ij}=1/N\quad\text{for each }i.
\end{aligned}
\label{eq:transport_objective}
\end{equation}
With no column constraints, each row has an independent, strictly convex objective. The unique plan follows by applying a softmax over anchors and scaling each row by its source mass,
\begin{equation}
\mathbf P=N^{-1}\operatorname{softmax}_{\mathrm{row}}(-\mathbf C/\epsilon).
\label{eq:plan}
\end{equation}

Column $j$ gives the mass $m_j$ and feature barycenter $\overline{\mathbf x}_j$ received by anchor $\sigma_j$.
\begin{equation}
m_j=\sum_iP_{ij},\qquad
\overline{\mathbf x}_j=\frac{1}{m_j}\sum_iP_{ij}\mathbf x_i.
\label{eq:barycenter}
\end{equation}
We blend this barycenter with the anchor feature using $\beta\in[0,1]$. The carrier token keeps the anchor's position and receives an attention bias $b_j$ based on the effective number $Nm_j$ of source tokens it represents~\cite{bolya2023tome}.
\begin{equation}
\begin{aligned}
\widetilde{\mathbf x}_j&=(1-\beta)\mathbf x_{\sigma_j}
                       +\beta\,\overline{\mathbf x}_j,\\
b_j&=\log(Nm_j).
\end{aligned}
\label{eq:carrier}
\end{equation}
All aligned visual streams share the same plan and ordered anchor indices $\boldsymbol\sigma=(\sigma_1,\ldots,\sigma_M)$.

Adding $b_j$ to the key's attention logit multiplies its unnormalized weight by $Nm_j$. Under hard assignments this factor equals the group size. If keys, values, and masks are identical within each group and preserved by its carrier token, the biased attention recovers the original output~\cite{bolya2023tome}. We leave masks unchanged and add no bias to language or state keys.

\begin{table}[!b]
\caption{KGOT-VLA hyperparameters by pruning rate. $M$ is the number of carrier tokens per camera on compressed calls.}
\label{tab:parameters}
\centering
\setlength{\tabcolsep}{0pt}
\begin{tabular*}{\columnwidth}{@{\extracolsep{\fill}}llccc@{}}
\toprule
\textbf{Base policy} & & \textbf{50\%} & \textbf{75\%} & \textbf{87.5\%}\\
& & $M=128$ & $M=64$ & $M=32$\\
\midrule
\multicolumn{5}{@{}l}{\textit{LIBERO}}\\
$\pi_{0.5}$ & $\beta$ & 1.00 & 0.50 & 0.50\\
 & $\epsilon$ & \sci{1.56}{-3} & \sci{6.25}{-3} & \sci{3.13}{-3}\\
\addlinespace[2pt]
OpenVLA-OFT & $\beta$ & 0.50 & 0.50 & 0.50\\
 & $\epsilon$ & 0.05 & 0.05 & 0.05\\
\midrule
\multicolumn{5}{@{}l}{\textit{RoboTwin 2.0}}\\
FlashVLA $\pi_{0.5}$ & $\beta$ & 0.25 & 0.50 & \textemdash\\
 & $\epsilon$ & \sci{3.13}{-3} & \sci{6.25}{-3} & \textemdash\\
\addlinespace[2pt]
DM0.5 & $\beta$ & \sci{2.50}{-2} & 0.05 & \textemdash\\
 & $\epsilon$ & 0.05 & \sci{2.50}{-2} & \textemdash\\
\bottomrule
\end{tabular*}
\end{table}

\begin{table*}[t]
\caption{LIBERO success rates and inference costs on an RTX~4090. $\Delta$ is the change in overall success rate from Unpruned. Mem. denotes peak allocated GPU memory. Latency includes compression time (Comp.). Bold and underline indicate the best and second-best distinct values within each policy and pruning block.}
\label{tab:libero}
\centering
\setlength{\tabcolsep}{4.28pt}
\begin{tabular}{@{}>{\columncolor{white}[0pt][\tabcolsep]}p{162pt}rrrrrrrrrr>{\columncolor{white}[\tabcolsep][0pt]}r@{}}
\toprule
 & \multicolumn{6}{c}{\textbf{Success rate (\%)} $\uparrow$} & \multicolumn{5}{c}{\textbf{Inference efficiency}}\\
\cmidrule(lr){2-7}\cmidrule(l){8-12}
Method & Spatial & Object & Goal & Long & Overall & \shortstack{$\Delta$\\(pp) $\uparrow$} & \shortstack{GFLOPs\\$\downarrow$} & \shortstack{Mem.\\(GiB) $\downarrow$} & \shortstack{Comp.\\(ms) $\downarrow$} & \shortstack{Latency\\(ms) $\downarrow$} & \shortstack{Speedup\\$\uparrow$}\\
\midrule
\multicolumn{12}{@{}l@{}}{\textit{Base policy:} \textbf{OpenVLA-OFT}}\\
Unpruned & 97.6 & 98.8 & 98.8 & 92.8 & 97.00 & +0.00 & 8970.1 & 14.47 & N/A & 94.82 & $1.00\times$\\
\addlinespace[2pt]
EViT (50\%) & \best{98.4} & \best{98.8} & 97.2 & 88.2 & 95.65 & -1.35 & 5161.1 & \secondbest{14.46} & 1.66 & \best{70.10} & \best{1.35\ensuremath{\times}}\\
ToMe (50\%) & \secondbest{98.2} & 98.0 & 97.8 & 92.4 & 96.60 & -0.40 & 5168.9 & \best{14.45} & 22.01 & \secondbest{74.53} & \secondbest{1.27\ensuremath{\times}}\\
PuMer (50\%) & 98.0 & \secondbest{98.2} & \secondbest{98.6} & 92.6 & \secondbest{96.85} & \secondbest{-0.15} & 5964.0 & 14.68 & 4.92 & 88.64 & $1.07\times$\\
FastV (50\%) & \secondbest{98.2} & 95.8 & \secondbest{98.6} & 92.0 & 96.15 & -0.85 & 5866.0 & 15.36 & \best{0.50} & 82.53 & $1.15\times$\\
SparseVLM (50\%) & 96.0 & 98.0 & 98.2 & \secondbest{93.0} & 96.30 & -0.70 & 6264.1 & 14.74 & 5.74 & 92.00 & $1.03\times$\\
VLA-Pruner (50\% target, 42.50\% actual) & 97.2 & 97.6 & 98.2 & 92.4 & 96.35 & -0.65 & 6746.1 & 17.41 & 17.23 & 99.25 & $0.96\times$\\
SpecPrune-VLA (87.68\% adaptive) & 94.2 & 96.8 & 96.2 & 39.8 & 81.75 & -15.25 & \best{3534.0} & 15.93 & 7.86 & 90.09 & $1.05\times$\\
SAFE-Pruner (57.78\% adaptive) & 97.2 & 97.4 & \best{98.8} & 92.4 & 96.45 & -0.55 & \secondbest{4870.1} & 17.24 & \secondbest{0.63} & 74.92 & \secondbest{1.27\ensuremath{\times}}\\
\rowcolor{oursgray}
\textbf{Ours} (50\%) & \best{98.4} & 98.0 & 98.2 & \best{93.4} & \best{97.00} & \best{+0.00} & 5489.3 & 14.48 & 1.86 & 77.15 & $1.23\times$\\
\addlinespace[2pt]
FastV (75\%) & \best{98.8} & 60.6 & 95.8 & \secondbest{92.0} & 86.80 & -10.20 & \secondbest{4349.0} & 15.00 & \best{0.47} & \secondbest{69.94} & \secondbest{1.36\ensuremath{\times}}\\
SparseVLM (75\%) & 93.8 & 97.4 & \best{98.4} & \best{92.8} & 95.60 & -1.40 & 4773.0 & \secondbest{14.69} & 5.64 & 80.94 & $1.17\times$\\
VLA-Pruner (75\% target, 63.84\% actual) & 97.8 & \secondbest{98.4} & \secondbest{97.0} & \secondbest{92.0} & \secondbest{96.30} & \secondbest{-0.70} & 5662.3 & 17.26 & 8.78 & 79.08 & $1.20\times$\\
\rowcolor{oursgray}
\textbf{Ours} (75\%) & \secondbest{98.0} & \best{98.6} & \best{98.4} & \best{92.8} & \best{96.95} & \best{-0.05} & \best{3759.6} & \best{14.48} & \secondbest{1.82} & \best{62.47} & \best{1.52\ensuremath{\times}}\\
\addlinespace[2pt]
FastV (87.5\%) & \secondbest{96.4} & 52.8 & 92.4 & 87.6 & 82.30 & -14.70 & \secondbest{3596.2} & 14.88 & \best{0.46} & \secondbest{66.64} & \secondbest{1.42\ensuremath{\times}}\\
SparseVLM (87.5\%) & 86.2 & 75.8 & \secondbest{95.6} & 87.8 & 86.35 & -10.65 & 3628.1 & \secondbest{14.72} & 5.67 & 72.88 & $1.30\times$\\
VLA-Pruner (87.5\% target, 74.78\% actual) & \best{97.6} & \secondbest{98.2} & 94.0 & \secondbest{90.2} & \secondbest{95.00} & \secondbest{-2.00} & 5124.5 & 17.18 & 4.96 & 72.28 & $1.31\times$\\
\rowcolor{oursgray}
\textbf{Ours} (87.5\%) & \best{97.6} & \best{98.4} & \best{98.4} & \best{91.8} & \best{96.55} & \best{-0.45} & \best{2901.2} & \best{14.48} & \secondbest{1.67} & \best{58.60} & \best{1.62\ensuremath{\times}}\\
\midrule
\multicolumn{12}{@{}l@{}}{\textit{Base policy:} $\boldsymbol{\pi}_{\mathbf{0.5}}$}\\
Unpruned & 97.2 & 98.8 & 98.2 & 93.4 & 96.90 & +0.00 & 3632.5 & 7.10 & N/A & 54.28 & $1.00\times$\\
\addlinespace[2pt]
EViT (50\%) & 97.2 & 99.2 & 97.4 & \secondbest{93.0} & 96.70 & -0.20 & \best{2436.3} & \best{7.07} & 3.19 & \best{48.84} & \best{1.11\ensuremath{\times}}\\
ToMe (50\%) & 95.4 & \best{99.8} & \secondbest{98.2} & 90.8 & 96.05 & -0.85 & \secondbest{2440.1} & 7.15 & 25.58 & 58.61 & $0.93\times$\\
PuMer (50\%) & 93.6 & 98.2 & 97.8 & 90.4 & 95.00 & -1.90 & 2838.4 & 7.12 & 9.09 & 69.88 & $0.78\times$\\
FastV (50\%) & 98.2 & 98.8 & 97.4 & 90.8 & 96.30 & -0.60 & 2678.0 & 7.15 & \best{0.07} & 59.20 & $0.92\times$\\
SparseVLM (50\%) & \secondbest{98.4} & 98.8 & \best{98.8} & \best{93.8} & \best{97.45} & \best{+0.55} & 3014.7 & \secondbest{7.08} & 6.57 & 67.28 & $0.81\times$\\
VLA-Pruner (50\% target, 40.66\% actual) & 97.0 & \secondbest{99.6} & 97.4 & 92.8 & 96.70 & -0.20 & 2953.5 & 7.78 & 3.16 & 61.98 & $0.88\times$\\
SpecPrune-VLA (61.49\% adaptive) & 96.8 & 98.0 & 94.8 & 90.8 & 95.10 & -1.80 & 2751.5 & 8.63 & 14.13 & 66.27 & $0.82\times$\\
SAFE-Pruner (52.89\% adaptive) & 90.2 & 95.6 & 95.8 & 78.4 & 90.00 & -6.90 & 2744.8 & 7.47 & \secondbest{1.08} & 55.47 & $0.98\times$\\
\rowcolor{oursgray}
\textbf{Ours} (50\%) & \best{98.6} & 98.6 & 97.8 & 92.8 & \secondbest{96.95} & \secondbest{+0.05} & 2561.5 & \best{7.07} & 1.85 & \secondbest{49.98} & \secondbest{1.09\ensuremath{\times}}\\
\addlinespace[2pt]
FastV (75\%) & 80.6 & \best{99.6} & 89.8 & 80.0 & 87.50 & -9.40 & \secondbest{2207.1} & 7.17 & \best{0.05} & \secondbest{55.80} & \secondbest{0.97\ensuremath{\times}}\\
SparseVLM (75\%) & 96.0 & 97.6 & \secondbest{97.6} & 92.0 & 95.80 & -1.10 & 2618.1 & \secondbest{7.08} & 6.32 & 62.12 & $0.87\times$\\
VLA-Pruner (75\% target, 62.67\% actual) & \secondbest{96.4} & \secondbest{99.4} & \best{97.8} & \secondbest{92.2} & \secondbest{96.45} & \secondbest{-0.45} & 2385.4 & 7.71 & 2.36 & 58.31 & $0.93\times$\\
\rowcolor{oursgray}
\textbf{Ours} (75\%) & \best{96.6} & 99.2 & 97.4 & \best{92.8} & \best{96.50} & \best{-0.40} & \best{2031.5} & \best{7.06} & \secondbest{0.59} & \best{46.62} & \best{1.16\ensuremath{\times}}\\
\addlinespace[2pt]
FastV (87.5\%) & 21.2 & 84.6 & 55.2 & 29.2 & 47.55 & -49.35 & \secondbest{1973.3} & 7.12 & \best{0.05} & \secondbest{54.55} & \secondbest{1.00\ensuremath{\times}}\\
SparseVLM (87.5\%) & 88.0 & 92.4 & 87.8 & 80.2 & 87.10 & -9.80 & 2196.6 & \secondbest{7.09} & 6.34 & 60.77 & $0.89\times$\\
VLA-Pruner (87.5\% target, 71.97\% actual) & \secondbest{93.8} & \secondbest{98.0} & \best{96.4} & \secondbest{87.4} & \secondbest{93.90} & \secondbest{-3.00} & 2180.8 & 7.66 & 2.00 & 56.54 & $0.96\times$\\
\rowcolor{oursgray}
\textbf{Ours} (87.5\%) & \best{97.2} & \best{99.0} & \secondbest{96.2} & \best{90.6} & \best{95.75} & \best{-1.15} & \best{1768.3} & \best{7.05} & \secondbest{0.45} & \best{45.09} & \best{1.20\ensuremath{\times}}\\
\bottomrule
\end{tabular}
\end{table*}

The row constraint in Eq.~\eqref{eq:transport_objective} ensures that the masses sum to one and that the mass-weighted mean of the barycenters equals the source mean $\boldsymbol\mu=N^{-1}\sum_i\mathbf x_i$. Blending in the anchors can shift this mean. Substituting Eq.~\eqref{eq:barycenter} into Eq.~\eqref{eq:carrier} and applying the triangle inequality gives
\begin{equation}
\left\|\sum_j m_j\widetilde{\mathbf x}_j-\boldsymbol\mu\right\|_2
\le (1-\beta)\sum_{i,j}P_{ij}
\left\|\mathbf x_{\sigma_j}-\mathbf x_i\right\|_2.
\label{eq:mean_bound}
\end{equation}

Algorithm~\ref{alg:graphot} summarizes replanning. Each request uses a snapshot $\mathcal H$ of the last adopted prediction's queries and timestamps. Without valid history or when pruning is disabled, the policy uses the full visual sequence $\mathcal V$ with its original positions and no added bias. The original decoder predicts $\mathbf A_t$ and records the new queries and timestamps in $\mathcal H_t$. The controller aligns the actions to the actual control step and updates the history only when it adopts the chunk.

\begin{table*}[tp]
\caption{RoboTwin 2.0 success rates and inference costs. Overall SR is the mean of the Clean and Randomized success rates. Notation and ranking follow Table~\ref{tab:libero}.}
\label{tab:robotwin}
\centering
\setlength{\tabcolsep}{4.28pt}
\begin{tabular}{@{}>{\columncolor{white}[0pt][\tabcolsep]}p{162pt}w{r}{32pt}w{r}{52pt}w{r}{33pt}rrrrr>{\columncolor{white}[\tabcolsep][0pt]}r@{}}
\toprule
 & \multicolumn{4}{c}{\textbf{Success rate (\%)} $\uparrow$} & \multicolumn{5}{c}{\textbf{Inference efficiency}}\\
\cmidrule(lr){2-5}\cmidrule(l){6-10}
Method & Clean & Randomized & Overall & \shortstack{$\Delta$\\(pp) $\uparrow$} & \shortstack{GFLOPs\\$\downarrow$} & \shortstack{Mem.\\(GiB) $\downarrow$} & \shortstack{Comp.\\(ms) $\downarrow$} & \shortstack{Latency\\(ms) $\downarrow$} & \shortstack{Speedup\\$\uparrow$}\\
\midrule
\multicolumn{10}{@{}l@{}}{\textit{Base policy:} \textbf{FlashVLA $\boldsymbol{\pi}_{\mathbf{0.5}}$}}\\
Unpruned & 91.32 & 89.72 & 90.52 & +0.00 & 4715.6 & 8.85 & N/A & 55.09 & $1.00\times$\\
\addlinespace[2pt]
EViT (50\%) & 88.74 & 87.50 & 88.12 & -2.40 & \secondbest{2920.4} & 8.63 & 1.55 & \best{42.84} & \best{1.29\ensuremath{\times}}\\
ToMe (50\%) & 89.42 & 87.14 & 88.28 & -2.24 & 2926.1 & 8.69 & 5.73 & 46.31 & $1.19\times$\\
PuMer (50\%) & 88.78 & 88.14 & 88.46 & -2.06 & 3523.3 & 8.81 & 2.15 & 48.63 & $1.13\times$\\
FastV (50\%) & 89.96 & \secondbest{89.44} & 89.70 & -0.82 & 3372.6 & 8.70 & \best{0.32} & 45.83 & $1.20\times$\\
SparseVLM (50\%) & 89.58 & 89.06 & 89.32 & -1.20 & 3794.3 & \best{8.47} & 5.76 & 57.99 & $0.95\times$\\
VLA-Pruner (50\% target, 40.40\% actual) & \secondbest{90.36} & 89.24 & \secondbest{89.80} & \secondbest{-0.72} & 3708.5 & \secondbest{8.55} & 4.00 & 50.07 & $1.10\times$\\
SpecPrune-VLA (87.70\% adaptive) & 63.22 & 68.48 & 65.85 & -24.67 & \best{2840.6} & 11.33 & 29.08 & 70.56 & $0.78\times$\\
SAFE-Pruner (22.58\% adaptive) & 90.24 & 89.10 & 89.67 & -0.85 & 4111.4 & 8.89 & 3.25 & 54.82 & $1.01\times$\\
\rowcolor{oursgray}
\textbf{Ours} (50\%) & \best{90.88} & \best{89.76} & \best{90.32} & \best{-0.20} & 3106.9 & 8.60 & \secondbest{1.54} & \secondbest{43.67} & \secondbest{1.26\ensuremath{\times}}\\
\addlinespace[2pt]
FastV (75\%) & 85.24 & 84.56 & 84.90 & -5.62 & \secondbest{2704.1} & 8.66 & \best{0.32} & \secondbest{43.54} & \secondbest{1.27\ensuremath{\times}}\\
SparseVLM (75\%) & 86.20 & \secondbest{86.14} & 86.17 & -4.35 & 3197.2 & \secondbest{8.57} & 5.31 & 48.83 & $1.13\times$\\
VLA-Pruner (75\% target, 61.57\% actual) & \secondbest{86.52} & 85.94 & \secondbest{86.23} & \secondbest{-4.29} & 3186.5 & 8.58 & 2.32 & 43.77 & $1.26\times$\\
\rowcolor{oursgray}
\textbf{Ours} (75\%) & \best{89.82} & \best{87.90} & \best{88.86} & \best{-1.66} & \best{2315.7} & \best{8.53} & \secondbest{1.49} & \best{37.58} & \best{1.47\ensuremath{\times}}\\
\midrule
\multicolumn{10}{@{}l@{}}{\textit{Base policy:} \textbf{DM0.5}}\\
Unpruned & 93.38 & 93.06 & 93.22 & +0.00 & 9672.7 & 13.78 & N/A & 100.92 & $1.00\times$\\
\addlinespace[2pt]
EViT (50\%) & 91.08 & 92.06 & 91.57 & -1.65 & 6984.3 & 13.85 & 2.49 & 84.04 & $1.20\times$\\
ToMe (50\%) & 81.18 & 78.96 & 80.07 & -13.15 & \secondbest{6977.1} & \secondbest{13.77} & \secondbest{1.68} & \secondbest{83.10} & \secondbest{$1.21\times$}\\
PuMer (50\%) & 89.66 & 90.34 & 90.00 & -3.22 & 7353.0 & 16.02 & 2.84 & 90.83 & $1.11\times$\\
FastV (50\%) & 91.02 & 90.50 & 90.76 & -2.46 & 7134.0 & \best{13.66} & \best{0.14} & 85.89 & 1.17\ensuremath{\times}\\
SparseVLM (50\%) & 84.04 & 84.88 & 84.46 & -8.76 & 7581.5 & 16.52 & 13.34 & 100.70 & $1.00\times$\\
VLA-Pruner (50\% target, 21.16\% actual) & \secondbest{93.08} & \secondbest{93.10} & \secondbest{93.09} & \secondbest{-0.13} & 8651.9 & 14.26 & 8.34 & 98.06 & $1.03\times$\\
SpecPrune-VLA (88.83\% adaptive) & 74.58 & 77.94 & 76.26 & -16.96 & \best{5770.5} & 14.96 & 53.80 & 136.80 & $0.74\times$\\
SAFE-Pruner (15.02\% adaptive) & 92.72 & 92.22 & 92.47 & -0.75 & 9075.3 & 14.51 & 3.52 & 109.82 & $0.92\times$\\
\rowcolor{oursgray}
\textbf{Ours} (50\%) & \best{93.42} & \best{93.12} & \best{93.27} & \best{+0.05} & 6993.7 & 13.80 & 2.13 & \best{79.56} & \best{1.27\ensuremath{\times}}\\
\addlinespace[2pt]
FastV (75\%) & 86.40 & 84.08 & 85.24 & -7.98 & \secondbest{5907.7} & \best{13.58} & \best{0.13} & \secondbest{79.48} & \secondbest{1.27\ensuremath{\times}}\\
SparseVLM (75\%) & 68.60 & 68.36 & 68.48 & -24.74 & 6446.9 & 16.07 & 13.63 & 91.50 & $1.10\times$\\
VLA-Pruner (75\% target, 32.00\% actual) & \best{93.36} & \best{92.72} & \best{93.04} & \best{-0.18} & 8152.1 & 14.18 & 6.49 & 87.99 & $1.15\times$\\
\rowcolor{oursgray}
\textbf{Ours} (75\%) & \secondbest{92.60} & \secondbest{91.96} & \secondbest{92.28} & \secondbest{-0.94} & \best{5690.5} & \secondbest{13.70} & \secondbest{2.29} & \best{71.42} & \best{1.41\ensuremath{\times}}\\
\bottomrule
\end{tabular}
\end{table*}

\begingroup
\makeatletter
\let\ftype@figure\ftype@table
\makeatother
\begin{figure*}[tp]
\centering
\includegraphics[width=0.92\textwidth]{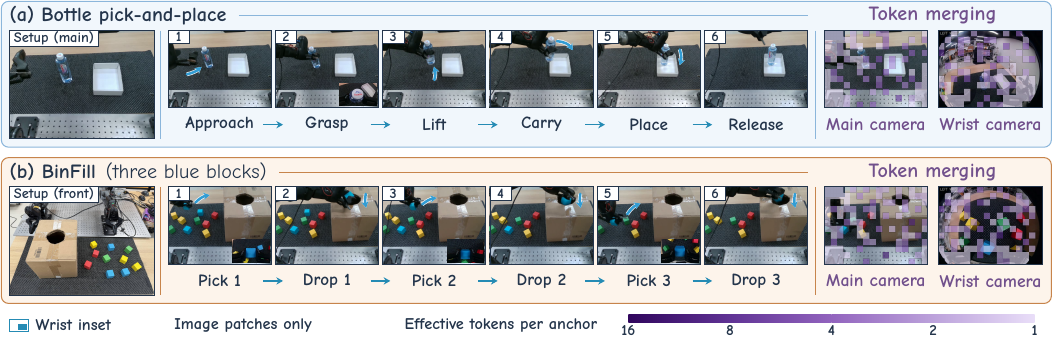}
\caption{Physical-robot manipulation sequences with KGOT-VLA.}
\label{fig:real}
\end{figure*}
\endgroup

\section{Experiments}
\label{sec:experiments}

We evaluate OpenVLA-OFT and $\pi_{0.5}$ on LIBERO, and FlashVLA $\pi_{0.5}$ and DM0.5 on RoboTwin 2.0.

\subsection{Simulation Experimental Setup}
\label{sec:setup}
\subsubsection{Benchmarks}
LIBERO evaluates language-conditioned manipulation across Spatial, Object, Goal, and Long (LIBERO-10) suites~\cite{liu2023libero}. Each suite contains 10 tasks with 50 official initial states, giving 500 episodes per suite and 2,000 per policy and budget.
RoboTwin 2.0 evaluates bimanual manipulation across 50 tasks in Clean and domain-randomized (Randomized) environments~\cite{chen2025robotwin2}, with 100 episodes per task per environment (10,000 episodes per setting).

\subsubsection{Compression Settings}
Table~\ref{tab:parameters} gives the compression hyperparameters for each policy and budget. OpenVLA-OFT uses the same parameters at all three budgets.
We evaluate all policies synchronously in simulation and follow the default execution settings of their respective evaluation configurations on LIBERO and RoboTwin 2.0. The default prediction horizon and replanning interval $(T_a,E)$, measured in action steps, are $(50,10)$ for $\pi_{0.5}$ and $(8,8)$ for OpenVLA-OFT on LIBERO, and $(20,16)$ for FlashVLA $\pi_{0.5}$ and $(50,50)$ for DM0.5 on RoboTwin 2.0.

\subsubsection{Comparison Methods}
KGOT-VLA obtains historical queries from each policy's action prediction pathway. We compare with EViT~\cite{liang2022evit}, PuMer~\cite{cao2023pumer}, FastV~\cite{chen2024fastv}, SparseVLM~\cite{zhang2025sparsevlm}, ToMe~\cite{bolya2023tome}, VLA-Pruner~\cite{liu2026vlapruner}, SpecPrune-VLA~\cite{wang2026specprune}, and SAFE-Pruner~\cite{ma2026safe}. EViT and ToMe compress tokens at the VLM input. PuMer operates within the language backbone. VLA-Pruner may prune fewer tokens than its target specifies. SpecPrune-VLA varies the pruning rate across action phases and decoder layers. For SAFE-Pruner, the reported rate averages over all predictions, including those that use the full visual sequence. On OpenVLA-OFT, for example, a similarity test determines whether to prune 75\% of the visual tokens or keep them all.

\begin{table*}[tp]
\caption{Physical-robot success rates for $\pi_{0.5}$. $\Delta$ is the change from Unpruned in percentage points. Bold marks the best results across all settings, including ties.}
\label{tab:real}
\centering
\setlength{\tabcolsep}{15.17pt}
\begin{tabular}{@{}lccccccc@{}}
\toprule
& & \multicolumn{3}{c}{\textbf{Bottle pick-and-place}} & \multicolumn{3}{c}{\textbf{BinFill}}\\
\cmidrule(lr){3-5}\cmidrule(lr){6-8}
Method & Pruning (\%) & Successes / trials & SR (\%) $\uparrow$ & $\Delta$ (pp) & Successes / trials & SR (\%) $\uparrow$ & $\Delta$ (pp)\\
\midrule
Unpruned & 0.0 & 28/30 & 93.33 & +0.00 & \best{25/30} & \best{83.33} & \best{+0.00}\\
\textbf{Ours} & 50.0 & \best{29/30} & \best{96.67} & \best{+3.33} & \best{25/30} & \best{83.33} & \best{+0.00}\\
\textbf{Ours} & 75.0 & 28/30 & 93.33 & +0.00 & \best{25/30} & \best{83.33} & \best{+0.00}\\
\bottomrule
\end{tabular}
\end{table*}

\begin{table*}[!t]
\caption{LIBERO Component Ablations at 87.5\% Pruning. Bold and underline mark the top two distinct values among compressed methods per policy.}
\label{tab:ablation}
\centering
\setlength{\tabcolsep}{10.87pt}
\begin{tabular}{@{}>{\columncolor{white}[0pt][\tabcolsep]}lrrrrrrrrr>{\columncolor{white}[\tabcolsep][0pt]}r@{}}
\toprule
 & \multicolumn{5}{c}{\textbf{$\boldsymbol{\pi}_{\mathbf{0.5}}$ (SR $\uparrow$)}} & \multicolumn{5}{c}{\textbf{OpenVLA-OFT (SR $\uparrow$)}}\\
\cmidrule(lr){2-6}\cmidrule(l){7-11}
Variant & Spatial & Object & Goal & Long & Overall & Spatial & Object & Goal & Long & Overall\\
\midrule
Unpruned & 97.2 & 98.8 & 98.2 & 93.4 & 96.90 & 97.6 & 98.8 & 98.8 & 92.8 & 97.00\\
\rowcolor{oursgray}
\textbf{Ours} & \best{97.2} & \best{99.0} & \best{96.2} & \best{90.6} & \best{95.75} & \secondbest{97.6} & \secondbest{98.4} & \secondbest{98.4} & \best{91.8} & \best{96.55}\\
Anchor features ($\beta=0$) & \best{97.2} & \best{99.0} & \secondbest{94.6} & \secondbest{89.4} & \secondbest{95.05} & 97.2 & 96.6 & 97.6 & 88.8 & 95.05\\
Visual-only kernel ($\gamma=0$) & \secondbest{96.4} & \secondbest{98.4} & \best{96.2} & 87.8 & 94.70 & 97.4 & 98.0 & \best{98.6} & \secondbest{90.6} & \secondbest{96.15}\\
No mass bias ($b_j=0$) & 94.6 & 98.0 & 92.4 & 83.8 & 92.20 & \best{98.6} & \best{98.6} & 95.8 & 88.4 & 95.35\\
Diagonal-only selection & 87.6 & 95.4 & 83.0 & 77.0 & 85.75 & 93.0 & 91.4 & 85.8 & 63.8 & 83.50\\
\bottomrule
\end{tabular}
\end{table*}

\subsubsection{Metrics}
We report success rate (SR) and its change relative to the unpruned reference in percentage points ($\Delta$).
We measure inference efficiency on an RTX~4090 and report prediction latency, compression time, and peak allocated PyTorch GPU memory. Speedup divides the unpruned prediction latency by the compressed prediction latency.

\subsection{Simulation Results}
On LIBERO (Table~\ref{tab:libero}), OpenVLA-OFT with KGOT-VLA reaches 97.00\%, 96.95\%, and 96.55\% success at 50\%, 75\%, and 87.5\% pruning, respectively, compared with 97.00\% unpruned. At the 87.5\% pruning setting, the prediction latency falls from 94.82 to 58.60~ms, with peak allocated GPU memory at about 14.5~GiB in both settings. At 50\%, KGOT-VLA reaches 93.4\% on LIBERO-Long in 77.15~ms per prediction, and EViT reaches 88.2\% on Long and 95.65\% overall in 70.10~ms. For $\pi_{0.5}$ at 75\%, KGOT-VLA reaches 96.50\% success in 46.62~ms, compared with 96.90\% success for the unpruned policy.

On RoboTwin 2.0 (Table~\ref{tab:robotwin}), 75\% pruning gives FlashVLA $\pi_{0.5}$ and DM0.5 speedups of $1.47\times$ and $1.41\times$, with success rates of 88.86\% and 92.28\%, respectively, down 1.66 and 0.94 percentage points from Unpruned. On DM0.5, VLA-Pruner removes only 32.00\% of visual tokens despite a 75\% target. Retaining more tokens may partly explain its higher overall SR (93.04\% versus 92.28\% for KGOT-VLA).
At 50\% pruning, FlashVLA $\pi_{0.5}$ has an overall SR of 90.32\%, while DM0.5 reaches 93.27\% success with KGOT-VLA and 93.22\% unpruned.

\subsection{Physical-Robot Evaluation Protocol}
The first task is to pick up a transparent mineral water bottle and place it at a designated location.
Because the background shows through the bottle, this task tests whether visual token pruning preserves the cues needed to locate and grasp it.

In \emph{BinFill}, the instruction specifies a block color and a count from one to three. A trial succeeds when the opaque bin contains only the specified number of blocks of that color.

At 75\% pruning on LIBERO-Long, FastV and SparseVLM reduce $\pi_{0.5}$ success from 93.4\% to 80.0\% and 92.0\%, respectively. KGOT-VLA retains 92.8\% with either backbone (Table~\ref{tab:libero}). BinFill tests whether a compressed policy can track task progress across successive placements on a physical robot.

For each task, we run 30 trials with unpruned $\pi_{0.5}$ and 30 each with KGOT-VLA at 50\% and 75\% pruning ($M=128$ and $M=64$ per camera, respectively).
The controller runs inference while executing the active chunk. When a new chunk arrives, the controller aligns it to the current control step and skips elapsed actions.

\subsection{Physical-Robot Results}
We evaluate both tasks on a Piper X robot. At 50\% and 75\% pruning, $\pi_{0.5}$ completes 29 and 28 of 30 bottle pick-and-place trials, respectively, compared with 28 of 30 unpruned (Table~\ref{tab:real}). On BinFill, all three settings succeed in 25 of 30 trials. The rollout in Fig.~\ref{fig:real} shows the pruned policy following the instruction to place three blue blocks in the bin, selecting and placing one block at a time. These trials show no observed drop in success on either task at the tested budgets.

\subsection{Ablation Studies}
Table~\ref{tab:ablation} compares four variants at 87.5\% pruning on LIBERO. Setting $\gamma=0$ tests how using visual affinities alone for both selection and transport affects task success. Diagonal-only selection tests whether independent scores $H_{ii}$ suffice for choosing anchors. Setting $\beta=0$ retains the anchor feature and its transport-derived mass bias. Setting $b_j=0$ removes the bias from the blended carrier tokens.

On LIBERO-Long, diagonal-only selection produces the largest observed drop, reducing success by 13.6 and 28.0 percentage points for $\pi_{0.5}$ and OpenVLA-OFT, respectively. Removing the action kernel reduces success by 2.8 and 1.2 points on Long, with differences within 0.8 points on Spatial, Object, and Goal. Removing mass bias lowers Long success by 6.8 and 3.4 points. Using anchor features with their mass biases lowers it by 1.2 and 3.0 points.

At 75\% pruning, the full and visual-only kernels share 73.4\%--74.1\% of anchors for $\pi_{0.5}$ and 82.0\%--85.5\% for OFT on LIBERO. These overlaps quantify how much selection changes when the action term is removed. The adaptively computed per-camera $\gamma$ averages 0.045--0.049 for $\pi_{0.5}$ and 0.030--0.035 for OpenVLA-OFT across LIBERO suites.

\section{Conclusion}
KGOT-VLA uses a shared affinity kernel to select complementary anchors and distribute source features before the first language layer of frozen VLA policies. On an RTX~4090, 87.5\% pruning on LIBERO speeds up prediction by $1.62\times$ for OpenVLA-OFT and $1.20\times$ for $\pi_{0.5}$, with success-rate drops of 0.45 and 1.15 percentage points, respectively. At 75\% pruning on RoboTwin 2.0, FlashVLA $\pi_{0.5}$ and DM0.5 achieve $1.47\times$ and $1.41\times$ prediction speedups, with success-rate drops of 1.66 and 0.94 points, respectively.
On the physical robot, $\pi_{0.5}$ at 75\% pruning matches the unpruned baseline on bottle pick-and-place~(28/30) and BinFill~(25/30).

\IEEEtriggeratref{25}
\bibliographystyle{IEEEtran}
\bibliography{IEEEfull}

\begin{thebibliography}{10}
\providecommand{\url}[1]{#1}
\csname url@samestyle\endcsname
\providecommand{\newblock}{\relax}
\providecommand{\bibinfo}[2]{#2}
\providecommand{\BIBentrySTDinterwordspacing}{\spaceskip=0pt\relax}
\providecommand{\BIBentryALTinterwordstretchfactor}{4}
\providecommand{\BIBentryALTinterwordspacing}{\spaceskip=\fontdimen2\font plus
\BIBentryALTinterwordstretchfactor\fontdimen3\font minus
  \fontdimen4\font\relax}
\providecommand{\BIBforeignlanguage}[2]{{%
\expandafter\ifx\csname l@#1\endcsname\relax
\typeout{** WARNING: IEEEtran.bst: No hyphenation pattern has been}%
\typeout{** loaded for the language `#1'. Using the pattern for}%
\typeout{** the default language instead.}%
\else
\language=\csname l@#1\endcsname
\fi
#2}}
\providecommand{\BIBdecl}{\relax}
\BIBdecl

\bibitem{bai2026foundation}
S.~Bai \emph{et~al.}, ``Embodied robot manipulation in the era of foundation
  models: Planning and learning perspectives,'' \emph{IEEE Trans. Robot.},
  vol.~42, pp. 3924--3943, 2026, doi: 10.1109/TRO.2026.3734032.

\bibitem{brohan2023rt2}
B.~Zitkovich \emph{et~al.}, ``{RT-2}: Vision-language-action models transfer
  web knowledge to robotic control,'' in \emph{Proc. Conf. Robot Learn.
  (CoRL)}, ser. Proc. Mach. Learn. Res., vol. 229, 2023, pp. 2165--2183.

\bibitem{kim2024openvla}
M.~J. Kim \emph{et~al.}, ``{OpenVLA}: An open-source vision-language-action
  model,'' in \emph{Proc. Conf. Robot Learn. (CoRL)}, ser. Proc. Mach. Learn.
  Res., vol. 270, 2025, pp. 2679--2713.

\bibitem{black2025pi05}
K.~Black \emph{et~al.}, ``$\pi_{0.5}$: A vision-language-action model with
  open-world generalization,'' in \emph{Proc. Conf. Robot Learn. (CoRL)}, ser.
  Proc. Mach. Learn. Res., vol. 305, 2025, pp. 17--40.

\bibitem{oneill2024openx}
A.~O'Neill \emph{et~al.}, ``{Open X-Embodiment}: Robotic learning datasets and
  {RT-X} models,'' in \emph{Proc. IEEE Int. Conf. Robot. Autom. (ICRA)}, 2024,
  pp. 6892--6903, doi: 10.1109/ICRA57147.2024.10611477.

\bibitem{yang2025efficientvla}
Y.~Yang \emph{et~al.}, ``{EfficientVLA}: Training-free acceleration and
  compression for vision-language-action models,'' in \emph{Adv. Neural Inf.
  Process. Syst.}, vol.~38, 2025, pp. 45\,758--45\,781, doi:
  10.52202/085713-1365.

\bibitem{black2024pi0}
K.~Black \emph{et~al.}, ``$\pi_0$: A vision-language-action flow model for
  general robot control,'' in \emph{Proc. Robot. Sci. Syst. (RSS)}, 2025, doi:
  10.15607/RSS.2025.XXI.010.

\bibitem{wen2025tinyvla}
J.~Wen \emph{et~al.}, ``{TinyVLA}: Toward fast, data-efficient
  vision-language-action models for robotic manipulation,'' \emph{IEEE Robot.
  Autom. Lett.}, vol.~10, no.~4, pp. 3988--3995, Apr. 2025, doi:
  10.1109/LRA.2025.3544909.

\bibitem{julg2025rpd}
T.~J{\"u}lg, W.~Burgard, and F.~Walter, ``Refined policy distillation: From
  {VLA} generalists to {RL} experts,'' in \emph{Proc. IEEE/RSJ Int. Conf.
  Intell. Robots Syst. (IROS)}, 2025, pp. 11\,677--11\,684, doi:
  10.1109/IROS60139.2025.11246761.

\bibitem{pertsch2025fast}
K.~Pertsch \emph{et~al.}, ``{FAST}: Efficient action tokenization for
  vision-language-action models,'' in \emph{Proc. Robot. Sci. Syst. (RSS)},
  2025, doi: 10.15607/RSS.2025.XXI.012.

\bibitem{kim2025oft}
M.~J. Kim, C.~Finn, and P.~Liang, ``Fine-tuning vision-language-action models:
  Optimizing speed and success,'' in \emph{Proc. Robot. Sci. Syst. (RSS)},
  2025, doi: 10.15607/RSS.2025.XXI.017.

\bibitem{rao2021dynamicvit}
Y.~Rao, W.~Zhao, B.~Liu, J.~Lu, J.~Zhou, and C.-J. Hsieh, ``{DynamicViT}:
  Efficient vision transformers with dynamic token sparsification,'' in
  \emph{Adv. Neural Inf. Process. Syst.}, vol.~34, 2021, pp. 13\,937--13\,949.

\bibitem{rao2023spatial}
Y.~Rao, Z.~Liu, W.~Zhao, J.~Zhou, and J.~Lu, ``Dynamic spatial sparsification
  for efficient vision transformers and convolutional neural networks,''
  \emph{IEEE Trans. Pattern Anal. Mach. Intell.}, vol.~45, no.~9, pp.
  10\,883--10\,897, Sep. 2023, doi: 10.1109/TPAMI.2023.3263826.

\bibitem{yin2022avit}
H.~Yin, A.~Vahdat, J.~M. Alvarez, A.~Mallya, J.~Kautz, and P.~Molchanov,
  ``{A-ViT}: Adaptive tokens for efficient vision transformer,'' in \emph{Proc.
  IEEE/CVF Conf. Comput. Vis. Pattern Recognit. (CVPR)}, 2022, pp.
  10\,809--10\,818, doi: 10.1109/CVPR52688.2022.01054.

\bibitem{liang2022evit}
Y.~Liang, C.~Ge, Z.~Tong, Y.~Song, J.~Wang, and P.~Xie, ``Not all patches are
  what you need: Expediting vision transformers via token reorganizations,'' in
  \emph{Proc. Int. Conf. Learn. Represent. (ICLR)}, 2022.

\bibitem{bolya2023tome}
D.~Bolya, C.-Y. Fu, X.~Dai, P.~Zhang, C.~Feichtenhofer, and J.~Hoffman, ``Token
  merging: Your {ViT} but faster,'' in \emph{Proc. Int. Conf. Learn. Represent.
  (ICLR)}, 2023.

\bibitem{chen2024fastv}
L.~Chen \emph{et~al.}, ``An image is worth 1/2 tokens after layer 2:
  Plug-and-play inference acceleration for large vision-language models,'' in
  \emph{Proc. Eur. Conf. Comput. Vis. (ECCV)}, 2024, pp. 19--35, doi:
  10.1007/978-3-031-73004-7\_2.

\bibitem{zhang2025sparsevlm}
Y.~Zhang \emph{et~al.}, ``{SparseVLM}: Visual token sparsification for
  efficient vision-language model inference,'' in \emph{Proc. Int. Conf. Mach.
  Learn. (ICML)}, ser. Proc. Mach. Learn. Res., vol. 267, 2025, pp.
  74\,840--74\,857.

\bibitem{cao2023pumer}
Q.~Cao, B.~Paranjape, and H.~Hajishirzi, ``{PuMer}: Pruning and merging tokens
  for efficient vision language models,'' in \emph{Proc. Annu. Meet. Assoc.
  Comput. Linguist. (ACL)}, vol.~1, 2023, pp. 12\,890--12\,903, doi:
  10.18653/v1/2023.acl-long.721.

\bibitem{zhang2025cdpruner}
Q.~Zhang \emph{et~al.}, ``Beyond attention or similarity: Maximizing
  conditional diversity for token pruning in {MLLMs},'' in \emph{Adv. Neural
  Inf. Process. Syst.}, vol.~38, 2025, pp. 28\,761--28\,791, doi:
  10.52202/085713-0855.

\bibitem{wang2026specprune}
H.~Wang \emph{et~al.}, ``{SpecPrune-VLA}: Accelerating vision-language-action
  models via action-aware self-speculative pruning,'' in \emph{Proc. Int. Conf.
  Mach. Learn. (ICML)}, ser. Proc. Mach. Learn. Res., vol. 306, 2026, pp.
  131\,532--131\,552.

\bibitem{liu2026vlapruner}
Z.~Liu \emph{et~al.}, ``Bridging the semantic-action gap in visual token
  pruning for efficient {VLA} inference,'' 2026, arXiv:2511.16449v5.

\bibitem{ma2026safe}
S.~Ma \emph{et~al.}, ``{SAFE-Pruner}: Semantic attention-guided future-aware
  token pruning for efficient vision-language-action manipulation,'' in
  \emph{Proc. Eur. Conf. Comput. Vis. (ECCV)}, ser. Lecture Notes in Computer
  Science, vol. 17049, 2026, pp. 163--180, doi: 10.1007/978-3-032-37362-5\_9.

\bibitem{shi2026saprune}
T.~Shi, H.~Xiong, Z.~Gong, Q.~Lu, and L.~Li, ``When and what to prune?
  {Stage-aware} visual token pruning for efficient {VLA},'' 2026,
  arXiv:2610.05273v1.

\bibitem{ye2026teamvla}
Y.~Ye, J.~Ma, J.~Cen, and Z.~Lu, ``Token expand-merge: Training-free token
  compression for vision-language-action models,'' \emph{IEEE Robot. Autom.
  Lett.}, vol.~11, no.~8, pp. 9279--9286, Aug. 2026, doi:
  10.1109/LRA.2026.3703265.

\bibitem{yin2026aviot}
W.~Yin \emph{et~al.}, ``Aggregating visual information with optimal transport
  for {VideoLM} token compression,'' 2026, arXiv:2608.20473v2.

\bibitem{kang2026ottvid}
M.~Kang \emph{et~al.}, ``{OTT-Vid}: Optimal transport temporal token
  compression for video large language models,'' 2026, arXiv:2605.11803.

\bibitem{harbrecht2012cholesky}
H.~Harbrecht, M.~Peters, and R.~Schneider, ``On the low-rank approximation by
  the pivoted {Cholesky} decomposition,'' \emph{Appl. Numer. Math.}, vol.~62,
  no.~4, pp. 428--440, Apr. 2012, doi: 10.1016/j.apnum.2011.10.001.

\bibitem{cuturi2013sinkhorn}
M.~Cuturi, ``{Sinkhorn} distances: Lightspeed computation of optimal
  transport,'' in \emph{Adv. Neural Inf. Process. Syst.}, vol.~26, 2013, pp.
  2292--2300.

\bibitem{liu2023libero}
B.~Liu \emph{et~al.}, ``{LIBERO}: Benchmarking knowledge transfer for lifelong
  robot learning,'' in \emph{Adv. Neural Inf. Process. Syst.}, vol.~36, 2023,
  pp. 44\,776--44\,791, doi: 10.52202/075280-1939.

\bibitem{chen2025robotwin2}
T.~Chen \emph{et~al.}, ``{RoboTwin} 2.0: A scalable data generator and
  benchmark with strong domain randomization for robust bimanual robotic
  manipulation,'' in \emph{Proc. Int. Conf. Mach. Learn. (ICML)}, ser. Proc.
  Mach. Learn. Res., vol. 306, 2026, pp. 13\,673--13\,699.

\end{thebibliography}

\end{document}